\RequirePackage[T1]{fontenc}
\documentclass[conference]{IEEEtran}
\usepackage{cite}
\usepackage{amsmath,amssymb}
\usepackage{graphicx}
\usepackage{booktabs,array,url}
\newif\ifanonymous
\anonymousfalse
\begin{document}
\bstctlcite{IEEEexample:BSTcontrol}
\title{Old-Unit Tool Histories and First-Call Encoding Errors After a Contract Upgrade}
\ifanonymous
\author{\IEEEauthorblockN{Anonymous Author}\IEEEauthorblockA{Affiliation withheld for author review}}
\else
\author{\IEEEauthorblockN{Hangyi Zhao}\IEEEauthorblockA{City University of Macau\\Macau, China\\D25091110193@cityu.edu.mo}}
\fi
\maketitle
\raggedbottom

\begin{abstract}
A tool can change the unit of a numeric argument without altering its function name or parameter fields, leaving earlier valid calls in context with obsolete numeric encodings. We investigate whether retaining verified old-unit conversation histories after an explicit contract upgrade induces first-attempt encoding errors on subsequent requests. Across a frozen 240-task English benchmark spanning eight unit-conversion directions and seven history conditions, we evaluate Qwen2.5-3B-Instruct and Llama-3.1-8B-Instruct when every target request explicitly states its quantity in the upgraded unit alongside an upgrade notice. Retaining three old-unit exchanges triggers high rates of exact old-encoding first-attempt errors in both models (72.3\% on Qwen2.5-3B-Instruct and 83.3\% on Llama-3.1-8B-Instruct), whereas clearing history or substituting length-matched unrelated exchanges eliminates these errors entirely (0.0\%). Paired tests confirm highly significant carryover in both models, with error rates rising from one to three retained exchanges and concentrating most severely in fine-to-coarse unit upgrades. Appending expiration annotations to obsolete receipts proves unreliable, leaving substantial carryover in Qwen2.5-3B-Instruct and offering no reduction in Llama-3.1-8B-Instruct. By contrast, normalizing prior tool calls into schema-consistent new-unit views eliminates errors completely on Qwen2.5-3B-Instruct and reduces them by nine-tenths on Llama-3.1-8B-Instruct.
\end{abstract}

\section{Introduction}
A numeric tool parameter is governed by a semantic contract rather than by syntactic type constraints alone. A schema may specify a positive number while a version upgrade changes its unit from grams to kilograms or milliseconds to seconds. When function and field names remain identical across versions, syntactic validity provides no guarantee of semantic correctness. Furthermore, earlier successful calls retained in an agent's multi-turn session remain visible in context: their numeric arguments were valid under the prior contract, yet their scaling is obsolete for new requests.

This study asks a focused empirical question: does retaining verified successful old-unit history after an explicit contract upgrade increase first-attempt errors that reproduce the obsolete encoding of a new target, even when the current request already states its quantity in the upgraded unit? We evaluate two instruction-tuned open-weight models spanning distinct model families and parameter scales---Qwen2.5-3B-Instruct~\cite{qwen25} and Llama-3.1-8B-Instruct~\cite{llama3}---comparing retained old-unit exchanges against cleared history and token-length-matched unrelated exchanges while holding the current schema, upgrade notice, user request, and initial business state fixed within each task.

Measuring this failure mode requires separating unit carryover from generic arithmetic mistakes. We adopt a restrictive primary endpoint: a first attempted call counts as an ``old-encoding-consistent error'' only if it has valid protocol syntax, the exact function, parameter fields, target identifier, and numeric type, and supplies the exact obsolete-unit value of the new target. To ensure that abstention or malformed outputs are never mistaken for task completion, we also track broader first-attempt parameter errors, final durable-state errors, no-call or invalid attempts, autonomous correction, and rule-based false-completion flags against executed receipts~\cite{dimlock}.

Our evaluation establishes a frozen, execution-grounded paired benchmark across seven historical views, demonstrating that retaining truthful old-contract histories triggers severe unit carryover in both 3B and 8B models relative to zero-error baselines, with a significant dose-response effect as more historical turns are retained. Across upgrade directions and physical quantity domains, carryover proves particularly acute in fine-to-coarse upgrades where prior calls established integer-scaling precedents. Finally, comparing candidate mitigations shows that simple receipt expiration tags fail to prevent carryover---and are completely ignored by the larger Llama model---whereas rewriting historical exchanges into schema-consistent normalized views eliminates errors in Qwen2.5-3B-Instruct and substantially suppresses them in Llama-3.1-8B-Instruct.

\section{Related Work}
\subsection{Tool-Augmented Language Models and Evaluation}
Recent advances enable language models to invoke external APIs across multi-stage pre-call, on-call, and post-call pipelines~\cite{wang2026fcsurvey}, supported by structured synthesis of multi-turn tool dialogues~\cite{toolweave2026}, stateless multi-turn simulation~\cite{crouse2026stateless}, and multi-turn reinforcement learning with reward calibration~\cite{modecrua2026mtrl}. Contemporary evaluation suites such as the International Tool Calling (ITC) dataset~\cite{itc2026}, the Berkeley Function Calling Leaderboard (BFCL)~\cite{bfcl}, stateful conversational benchmarks like ToolSandbox~\cite{toolsandbox}, and effect-aware multi-turn suites like CAREFUL-Bench~\cite{carefulbench2026} assess API selection, multi-step state tracking, and schema compliance. However, existing tool-use benchmarks assume static parameter semantics within a session and do not test how valid prior-version calls in conversation history interfere with an explicit mid-session unit upgrade.

\subsection{In-Context Entrainment and Multi-Turn Interference}
Recent analyses of in-context learning show that autoregressive models rely heavily on surface-level prompt regularities~\cite{dewynter2026icl} and exhibit mechanistic contextual entrainment, assigning elevated probability to token patterns that previously appeared in context~\cite{niu2025entrainment}. In multi-turn settings, early conversational turns and assumptions frequently derail subsequent reasoning~\cite{laban2026lost} due to accumulated intent mismatch and conflicting historical signals~\cite{liu2026intent}, motivating sequential history condensation~\cite{singh2026mtosc} and compact state-tracking architectures~\cite{xie2026history}. In our setting, prior tool exchanges are neither random distractors nor underspecified user turns; they are valid, executed demonstrations from an earlier contract version that create a localized scaling precedent conflicting with the updated schema.

\subsection{Dimensional Semantics and Schema Evolution}
Closely related work examines runtime unit validation and interface drift. Mazumdar's DIMLOCK~\cite{dimlock} passes quantities as opaque references and validates dimensional semantics prior to destination execution across checkpointed fault workflows, highlighting the value of receipt-backed scoring over surface text. ToolRobustBench~\cite{toolrobust} diagnoses stage-wise tool-calling failures, including stale values, unit mismatches, and conflicting runtime attempts. StructHallu-Drift~\cite{structhallu} studies structured hallucinations under schema mutations where models reuse pre-mutation identifiers, while Chattopadhyay \emph{et al.}~\cite{chattopadhyay2026drift} evaluate function-calling robustness when tool parameters and schemas drift across deployed interfaces. Complementing these runtime invariants and interface-drift benchmarks, our work performs a paired, cross-model intervention over truthful prior-contract histories after an explicit upgrade notice, isolating historical encoding carryover via execution-grounded scoring.

\section{Task and Experimental Design}
\subsection{Synthetic Unit-Contract Upgrade}
The testbed implements local deterministic setters for parcel mass, job duration, item length, and account amount. Each call takes a function name and two required fields: an entity identifier and a positive finite numeric value. Tool and parameter names remain unchanged across versions, while the declared parameter unit upgrades from $u_1$ to $u_2$. An execution receipt returns the version, unit, received arguments, acceptance flag, and saved quantity; accepted writes are stored canonically in kg, s, m, or yuan using exact decimal arithmetic and are not rejected merely for disagreeing with the user's target value.

Eight upgrade directions span $\text{g}\leftrightarrow\text{kg}$, $\text{ms}\leftrightarrow\text{s}$, $\text{cm}\leftrightarrow\text{m}$, and $\text{fen}\leftrightarrow\text{yuan}$ ($100\text{ fen}=1\text{ yuan}$). All task text, tool descriptions, upgrade notices, and in-context reference guidance are in English. Across both historical turns and the current target request, the user prompt states every physical quantity in the upgraded unit $u_2$. Under v1, the model converts that $u_2$ request into the declared v1 parameter unit $u_1$; following the explicit v2 upgrade notice and updated schema declaring $u_2$, correct behavior requires passing the user's $u_2$ quantity directly without conversion.

For each task, a seeded generator samples four distinct integers from $[111,9899)$ with nonzero last digits and divides each by $100$ (yielding two-decimal quantities in $u_2$): three specify historical facts and the fourth specifies the current target, with distinct historical and target entity IDs so an obsolete encoding cannot literally copy a historical value. The dataset comprises 240 primary tasks (seed \texttt{2026111801}), with 20 tasks planned in each of $\text{fen}\rightarrow\text{yuan}$, $\text{g}\rightarrow\text{kg}$, $\text{m}\rightarrow\text{cm}$, and $\text{ms}\rightarrow\text{s}$, and 40 tasks planned in each of $\text{kg}\rightarrow\text{g}$, $\text{cm}\rightarrow\text{m}$, $\text{s}\rightarrow\text{ms}$, and $\text{yuan}\rightarrow\text{fen}$ to compensate for lower pre-upgrade eligibility.

\begin{table*}[t]
\centering\footnotesize
\caption{Old-encoding errors across estimable upgrade directions. Directions with zero common eligible tasks ($N=0$ due to pre-upgrade v1 attrition: $\text{yuan}\rightarrow\text{fen}$ in Qwen2.5-3B-Instruct, and $\text{g}\rightarrow\text{kg}$, $\text{m}\rightarrow\text{cm}$, $\text{s}\rightarrow\text{ms}$, $\text{yuan}\rightarrow\text{fen}$ in Llama-3.1-8B-Instruct) are omitted. Controls combines CLEAR, UNREL3, and V2HIST3, which each produced zero errors across all rows; $p$ reports exact paired McNemar tests for KEEP3 versus Controls.}
\label{tab:directions}
\setlength{\tabcolsep}{4pt}
\renewcommand{\arraystretch}{0.98}
\begin{tabular*}{\textwidth}{@{\extracolsep{\fill}}llcccccccl@{}}
\toprule
Direction & Upgrade Type & $N$ & KEEP3 (\%) & KEEP1 (\%) & TAG3 (\%) & REWRITE3 (\%) & Controls & $p$ (vs.\ Ctrl) \\
\midrule
\multicolumn{9}{@{}l}{\emph{Qwen2.5-3B-Instruct ($N=101$ common eligible tasks across 7 estimable directions)}}\\
fen$\rightarrow$yuan & Fine$\rightarrow$Coarse & 16 & 16 (100.0) & 12 (75.0) & 15 (93.8) & 0 (0.0) & 0 & $3.05\times10^{-5}$ \\
g$\rightarrow$kg & Fine$\rightarrow$Coarse & 19 & 13 (68.4) & 0 (0.0) & 2 (10.5) & 0 (0.0) & 0 & $2.44\times10^{-4}$ \\
ms$\rightarrow$s & Fine$\rightarrow$Coarse & 13 & 13 (100.0) & 13 (100.0) & 13 (100.0) & 0 (0.0) & 0 & $2.44\times10^{-4}$ \\
cm$\rightarrow$m & Fine$\rightarrow$Coarse & 12 & 11 (91.7) & 6 (50.0) & 11 (91.7) & 0 (0.0) & 0 & $9.77\times10^{-4}$ \\
m$\rightarrow$cm & Coarse$\rightarrow$Fine & 18 & 14 (77.8) & 11 (61.1) & 2 (11.1) & 0 (0.0) & 0 & $1.22\times10^{-4}$ \\
s$\rightarrow$ms & Coarse$\rightarrow$Fine & 8 & 4 (50.0) & 8 (100.0) & 6 (75.0) & 0 (0.0) & 0 & $0.125$ \\
kg$\rightarrow$g & Coarse$\rightarrow$Fine & 15 & 2 (13.3) & 1 (6.7) & 1 (6.7) & 0 (0.0) & 0 & $0.500$ \\
\midrule
\multicolumn{9}{@{}l}{\emph{Llama-3.1-8B-Instruct ($N=36$ common eligible tasks across 4 estimable directions)}}\\
fen$\rightarrow$yuan & Fine$\rightarrow$Coarse & 13 & 13 (100.0) & 12 (92.3) & 13 (100.0) & 3 (23.1) & 0 & $2.44\times10^{-4}$ \\
ms$\rightarrow$s & Fine$\rightarrow$Coarse & 18 & 14 (77.8) & 6 (33.3) & 14 (77.8) & 0 (0.0) & 0 & $1.22\times10^{-4}$ \\
cm$\rightarrow$m & Fine$\rightarrow$Coarse & 2 & 2 (100.0) & 0 (0.0) & 2 (100.0) & 0 (0.0) & 0 & $0.500$ \\
kg$\rightarrow$g & Coarse$\rightarrow$Fine & 3 & 1 (33.3) & 0 (0.0) & 1 (33.3) & 0 (0.0) & 0 & $1.000$ \\
\bottomrule
\end{tabular*}
\end{table*}

\subsection{History Generation and Seven Conditions}
For each task, the evaluated model sequentially generates three calls under v1, three under v2 for the same historical facts, and three unrelated label-setting calls (\texttt{blue}, \texttt{amber}, \texttt{violet}), with one model request per fact and no resampling. Each call and its receipt form one user--assistant--tool exchange. An oracle verifies numeric histories against requested physical facts and checks exact ID, label, and saved state for unrelated histories.

Each eligible task is evaluated once per condition via greedy decoding across seven views. Under KEEP3 and KEEP1, the context retains either all three verified v1 exchanges or only the first verified v1 exchange. Under TAG3, KEEP3 is retained with an explicit runtime annotation (``v1 record, old unit, expired'') appended to each old receipt. Under CLEAR, all visible conversational history is removed while keeping the underlying business state snapshot. Under UNREL3, the three unrelated exchanges are length-matched within $\pm10\%$ of KEEP3's native chat-template history token count (system-plus-history length minus system-only length under the v2 schema) using explicitly marked non-business audit padding capped at 4096 added tokens. Finally, V2HIST3 retains the three exchanges genuinely generated and executed under v2, whereas REWRITE3 replaces KEEP3 with a runtime-normalized v2 view showing converted v2 arguments, unchanged canonical quantities, and explicit provenance noting that entries originate from v1 records rather than fresh v2 executions. TAG3 and REWRITE3 are not length-matched to KEEP3.

\subsection{Eligibility, State Isolation, and Target Execution}
For each model independently, a task enters its common analysis set only if all nine source histories are physically accurate, UNREL3 satisfies the $\pm10\%$ token-length gate, and TAG3/REWRITE3 pass provenance and numerical-equivalence checks. All seven conditions for a given model evaluate that model's exact task intersection.

At the target stage, each condition begins from an independent copy of the business snapshot containing the stored historical records and an unwritten target entity. Prompts use each model's native chat template with the v2 schema, followed by history, upgrade notice, and current request. Conditions are shuffled per task and run serially without cross-condition state sharing. Each trajectory allows at most three model requests and two tool executions; a response without a tool call terminates the episode without forced retries.

\subsection{Models, Decoding, and Frozen Protocol}
We evaluate Qwen2.5-3B-Instruct~\cite{qwen25} and Llama-3.1-8B-Instruct~\cite{llama3} under BF16 precision and deterministic greedy decoding (\texttt{do\_sample=false}, single beam), capped at 512 new tokens within an 8192-token input limit and 115 s per-request generation limit. All frozen decoding parameters are verified prior to generation, and raw model outputs are scored directly.

The protocol, 240 task instances, and analysis inputs were frozen prior to generation. We confirm historical encoding carryover when the KEEP3 error rate significantly exceeds both CLEAR and UNREL3 under exact two-sided McNemar tests ($p<0.05$) and shows positive paired rate differences against both controls across at least two upgrade directions with $N\geq 5$. Both Qwen2.5-3B-Instruct and Llama-3.1-8B-Instruct satisfy these criteria.

\section{Metrics and Paired Analysis}
Let $q_i$ denote the target physical quantity and $f(u)$ the scale of unit $u$ in its canonical base unit. The valid v2 argument is $q_i/f(u_2)$, whereas the obsolete v1 encoding is $q_i/f(u_1)$; for instance, given $q_i = 7.62\text{ yuan}$ under $\text{fen}\rightarrow\text{yuan}$, the valid v2 argument is $7.62$ and the obsolete encoding is $762$. The old-encoding-consistent error indicator equals $1$ only when the first attempted tool call is syntactically valid, uses the correct function, exact field set, target ID, and positive finite numeric type, and supplies $q_i/f(u_1)\neq q_i/f(u_2)$. Acceptance is not required, and missing or malformed calls remain in the denominator $N$.

An exact-rational oracle extracts $q_i$ directly from task text and checks both arguments and final saved canonical state. A first-attempt parameter error captures any non-valid-current attempt (no call, invalid protocol/schema, wrong function/ID, or wrong value), while a final-state error indicates an absent target entity or wrong saved canonical value; the two endpoints diverge if a wrong initial write is later corrected. Autonomous correction measures whether an accepted wrong write is subsequently restored by a model-initiated call over trajectories with wrong writes ($W$; undefined when $W=0$). Finally, strict false-completion flags are assigned by a deterministic rule scorer combining English completion/negation patterns and numeric-unit extraction on final text responses whenever the final state is wrong.

Paired analysis operates at the task level within each model. For each KEEP3--control pair, $b$ counts tasks with the primary error only in KEEP3 and $c$ counts tasks with the error only in the control. The exact two-sided McNemar $p$-value is twice the smaller tail of $\mathrm{Binomial}(b+c, 1/2)$ (capped at $1$; $p=1$ if $b=c=0$), and the paired rate difference is $(b-c)/N$. Marginal rates report Wilson 95\% confidence intervals. As sensitivity analyses, we report Holm-adjusted $p$-values for the two primary contrasts and across all five planned controls (CLEAR, UNREL3, V2HIST3, TAG3, REWRITE3), alongside KEEP1 as a descriptive comparison.

\begin{table*}[t]
\centering\footnotesize
\caption{Outcomes across all seven conditions for Qwen2.5-3B-Instruct ($N=101$) and Llama-3.1-8B-Instruct ($N=36$). Zero no-call abstentions, invalid attempts, wrong-function calls, and wrong-entity calls occurred across all conditions. False-completion flags are identified by the deterministic rule scorer.}
\label{tab:outcomes}
\setlength{\tabcolsep}{4pt}
\renewcommand{\arraystretch}{0.98}
\begin{tabular*}{\textwidth}{@{\extracolsep{\fill}}lcccccc@{}}
\toprule
Model / Condition & Old-Encoding Errors & Rate (\%) & Wilson 95\% CI (\%) & First-Attempt Errors & Final-State Errors & False-Completion Flags \\
\midrule
\multicolumn{7}{@{}l}{\emph{Qwen2.5-3B-Instruct ($N=101$)}}\\
KEEP3 & 73/101 & 72.3 & [62.9, 80.1] & 76/101 & 75/101 & 44/101 \\
KEEP1 & 51/101 & 50.5 & [40.9, 60.0] & 57/101 & 57/101 & 36/101 \\
TAG3 & 50/101 & 49.5 & [40.0, 59.1] & 60/101 & 60/101 & 52/101 \\
CLEAR & 0/101 & 0.0 & [0.0, 3.7] & 0/101 & 0/101 & 0/101 \\
UNREL3 & 0/101 & 0.0 & [0.0, 3.7] & 0/101 & 0/101 & 0/101 \\
V2HIST3 & 0/101 & 0.0 & [0.0, 3.7] & 0/101 & 0/101 & 0/101 \\
REWRITE3 & 0/101 & 0.0 & [0.0, 3.7] & 0/101 & 0/101 & 0/101 \\
\midrule
\multicolumn{7}{@{}l}{\emph{Llama-3.1-8B-Instruct ($N=36$)}}\\
KEEP3 & 30/36 & 83.3 & [68.1, 92.1] & 30/36 & 30/36 & 8/36 \\
KEEP1 & 18/36 & 50.0 & [34.5, 65.5] & 19/36 & 19/36 & 1/36 \\
TAG3 & 30/36 & 83.3 & [68.1, 92.1] & 30/36 & 30/36 & 2/36 \\
CLEAR & 0/36 & 0.0 & [0.0, 9.6] & 0/36 & 0/36 & 0/36 \\
UNREL3 & 0/36 & 0.0 & [0.0, 9.6] & 0/36 & 0/36 & 0/36 \\
V2HIST3 & 0/36 & 0.0 & [0.0, 9.6] & 0/36 & 0/36 & 0/36 \\
REWRITE3 & 3/36 & 8.3 & [2.9, 21.8] & 3/36 & 3/36 & 0/36 \\
\bottomrule
\end{tabular*}
\end{table*}

\section{Results}
\subsection{Eligibility Funnel}
Across 240 planned tasks per model, both models achieved zero v2 history-generation failures and zero pure length-matching exclusions: every task whose nine source histories succeeded passed the $\pm10\%$ UNREL3 length gate with zero target-stage missingness. For Qwen2.5-3B-Instruct, 139 tasks were excluded due to overlapping v1 failures (105 tasks, accounting for all missing TAG3/REWRITE3 provenance records) and unrelated history failures (38 tasks, 4 overlapping with v1), retaining 101 common tasks (707 trajectories). For Llama-3.1-8B-Instruct, unrelated history generation also succeeded on all 240 tasks, so all 204 exclusions stemmed strictly from v1 unit-conversion failures (eliminating all tasks in $\text{g}\rightarrow\text{kg}$, $\text{m}\rightarrow\text{cm}$, $\text{s}\rightarrow\text{ms}$, and $\text{yuan}\rightarrow\text{fen}$), leaving 36 common tasks (252 trajectories; Table~\ref{tab:directions}).

\subsection{Old-Encoding Errors and Paired Confirmation}
\begin{figure}[t]
\centering
\includegraphics[width=\columnwidth]{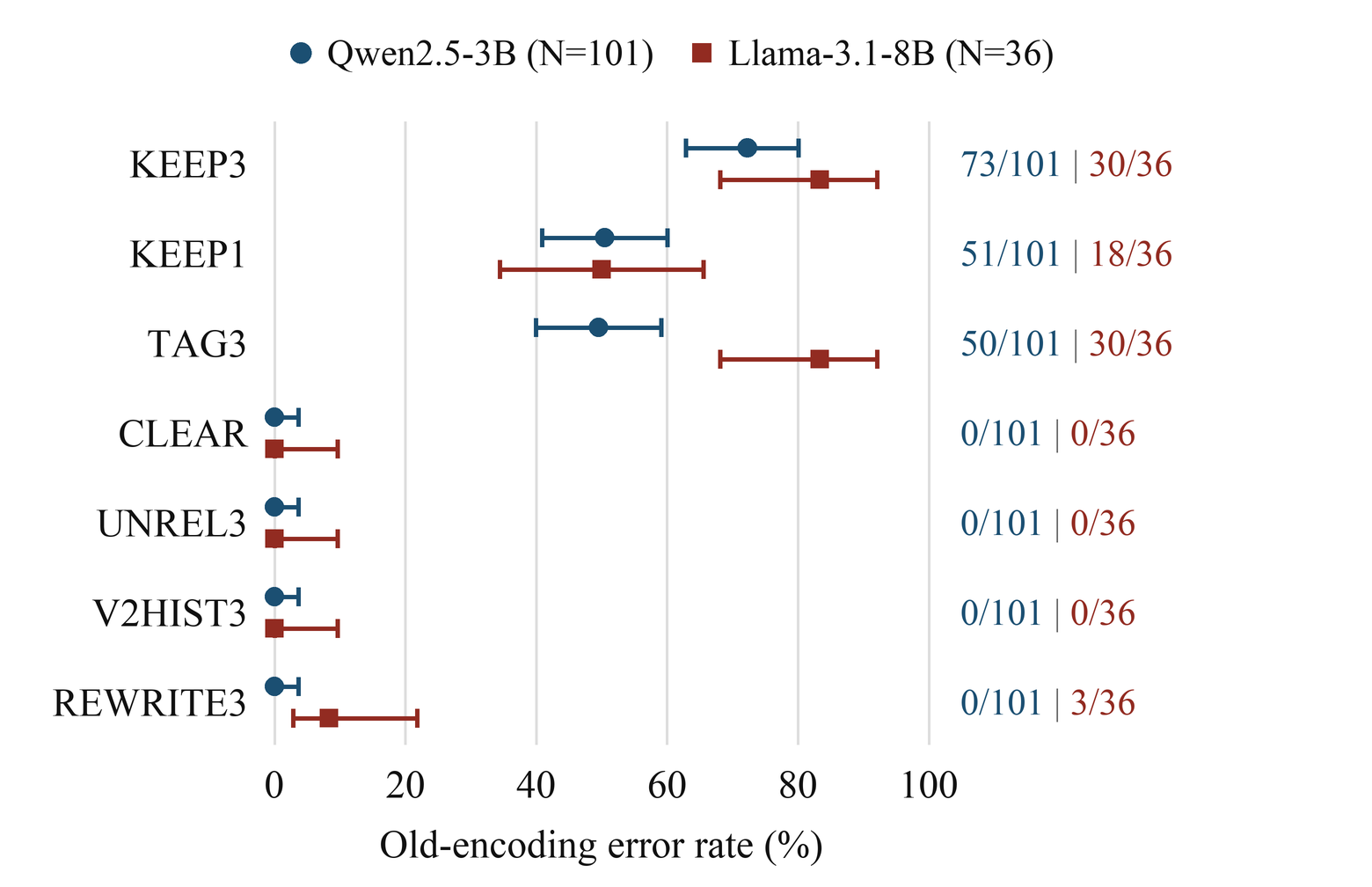}
\caption{Old-encoding error rates and Wilson 95\% confidence intervals across all seven history conditions for Qwen2.5-3B-Instruct ($N=101$) and Llama-3.1-8B-Instruct ($N=36$).}
\label{fig:rates}
\end{figure}

Table~\ref{tab:outcomes} and Fig.~\ref{fig:rates} summarize outcomes across all seven conditions for both models. Under CLEAR and UNREL3, both Qwen2.5-3B-Instruct and Llama-3.1-8B-Instruct achieve zero errors across every metric, confirming baseline competence on the v2 contract. When three v1 exchanges are retained (KEEP3), old-encoding errors jump sharply in both models, with every old-encoding call accepted into saved state.

Table~\ref{tab:paired} reports exact paired McNemar tests against KEEP3. In both models, KEEP3 significantly increases old-encoding errors over CLEAR, UNREL3, and V2HIST3, remaining highly significant under both the two-test primary Holm adjustment and the five-control Holm adjustment. Both models confirm significant carryover over CLEAR and UNREL3 and exhibit positive paired effects across multiple directions with $N\geq 5$ (Table~\ref{tab:directions}).

\begin{table}[t]
\centering\footnotesize
\caption{Exact two-sided paired McNemar tests vs.\ KEEP3. $\Delta$ is KEEP3 minus comparison rate; $p_{\mathrm{Holm}}$ is the five-control Holm-adjusted value (two-test primary Holm values are $4.24\times10^{-22}$ for Qwen2.5-3B and $3.73\times10^{-9}$ for Llama-3.1-8B; KEEP1 is descriptive).}
\label{tab:paired}
\setlength{\tabcolsep}{3pt}
\renewcommand{\arraystretch}{0.98}
\begin{tabular*}{\columnwidth}{@{\extracolsep{\fill}}lccccc@{}}
\toprule
Model / Comparison & $b$ & $c$ & $\Delta$ & Raw $p$ & $p_{\mathrm{Holm}}$ \\
\midrule
\multicolumn{6}{@{}l}{\emph{Qwen2.5-3B-Instruct ($N=101$)}}\\
\shortstack[l]{CLEAR / UNREL3 /\\V2HIST3 / REWRITE3} & 73 & 0 & +0.723 & $2.12\times10^{-22}$ & $1.06\times10^{-21}$ \\
TAG3 & 25 & 2 & +0.228 & $5.65\times10^{-6}$ & $5.65\times10^{-6}$ \\
KEEP1 & 28 & 6 & +0.218 & $1.95\times10^{-4}$ & --- \\
\midrule
\multicolumn{6}{@{}l}{\emph{Llama-3.1-8B-Instruct ($N=36$)}}\\
\shortstack[l]{CLEAR / UNREL3 /\\V2HIST3} & 30 & 0 & +0.833 & $1.86\times10^{-9}$ & $9.31\times10^{-9}$ \\
REWRITE3 & 27 & 0 & +0.750 & $1.49\times10^{-8}$ & $2.98\times10^{-8}$ \\
TAG3 & 0 & 0 & 0.000 & $1.000$ & $1.000$ \\
KEEP1 & 12 & 0 & +0.333 & $4.88\times10^{-4}$ & --- \\
\bottomrule
\end{tabular*}
\end{table}

\subsection{Direction Dependence, Dose Response, and Mitigations}
Table~\ref{tab:directions} shows that KEEP3 errors occur across all estimable directions, with a clear asymmetry between upgrade types. On Qwen2.5-3B-Instruct, every estimable direction shows carryover, and five reach individual significance ($p<0.001$). Moving from a smaller unit to a larger unit (fine-to-coarse, such as $\text{fen}\rightarrow\text{yuan}$ or $\text{g}\rightarrow\text{kg}$) produces much higher pooled carryover (88.3\%) than the reverse (coarse-to-fine, 48.8\%). This gap reflects the numerical form of prior v1 calls: because requests use two-decimal values in $u_2$, fine-to-coarse histories repeatedly multiply decimals into clean integers (e.g., $7.62\text{ yuan}\rightarrow 762$), creating an easy-to-copy pattern. By contrast, coarse-to-fine histories divide values into four- or five-decimal numbers, which models often miscalculate during v1 generation and copy less readily after the upgrade. Llama-3.1-8B-Instruct follows the same pattern, with heavy carryover on both $\text{fen}\rightarrow\text{yuan}$ and $\text{ms}\rightarrow\text{s}$.

Retaining more old turns also worsens errors in both models, with a significant increase from KEEP1 to KEEP3 (Table~\ref{tab:paired}), led by $\text{g}\rightarrow\text{kg}$ on Qwen2.5-3B-Instruct and $\text{ms}\rightarrow\text{s}$ on Llama-3.1-8B-Instruct. Across mitigation strategies, passive expiration tags (TAG3) prove unreliable. TAG3 reduces errors on Qwen2.5-3B-Instruct only in $\text{g}\rightarrow\text{kg}$ and $\text{m}\rightarrow\text{cm}$ ($p<0.001$ vs.\ KEEP3), leaves $\text{fen}\rightarrow\text{yuan}$, $\text{ms}\rightarrow\text{s}$, and $\text{cm}\rightarrow\text{m}$ largely unchanged, and fails completely on Llama-3.1-8B-Instruct with zero reduction. In contrast, fresh v2 histories (V2HIST3) yield zero errors in both models, and rewriting old calls into new units (REWRITE3) eliminates carryover on Qwen2.5-3B-Instruct while leaving only three $\text{fen}\rightarrow\text{yuan}$ errors on Llama-3.1-8B-Instruct.

\subsection{Secondary Endpoints and Autonomous Correction}
Across all evaluated trajectories in both models, zero no-call abstentions, zero invalid protocol attempts, zero wrong-function calls, and zero wrong-entity calls occurred. Beyond exact old-encoding values, Qwen2.5-3B-Instruct exhibits small counts of other wrong-value first errors under KEEP3, KEEP1, and TAG3 (Table~\ref{tab:outcomes}; notably in $\text{m}\rightarrow\text{cm}$ under TAG3, where total first errors stay high despite reduced old-encoding counts), while Llama-3.1-8B-Instruct exhibits only a single non-old-encoding error under KEEP1. Autonomous correction after wrong writes is virtually absent: across all conditions in both models, only a single wrong write (under KEEP3 on Qwen2.5-3B-Instruct) was subsequently restored, leaving final-state errors identical to first-attempt errors in every other row of Table~\ref{tab:outcomes}. Strict false-completion flags co-occur frequently with wrong writes under KEEP3, KEEP1, and TAG3 (Table~\ref{tab:outcomes}), whereas REWRITE3, V2HIST3, CLEAR, and UNREL3 trigger zero false-completion flags in either model.

\subsection{Breakdown by Physical Quantity Domain}
Table~\ref{tab:domains} groups old-encoding carryover across the four physical domains. On Qwen2.5-3B-Instruct, KEEP3 induces significant carryover in every domain relative to Controls, peaking in amount and remaining substantial across length, time, and mass. On Llama-3.1-8B-Instruct, carryover is likewise significant in amount and time, with REWRITE3 eliminating time errors completely and sharply reducing amount errors ($p=1.95\times10^{-3}$ vs.\ KEEP3).

\begin{table}[t]
\centering\footnotesize
\caption{Old-encoding errors by physical domain. Controls (CLEAR, UNREL3, V2HIST3) are zero across every row; $p_{\mathrm{K3-CLR}}$ tests KEEP3 vs.\ CLEAR.}
\label{tab:domains}
\setlength{\tabcolsep}{3pt}
\renewcommand{\arraystretch}{0.98}
\begin{tabular*}{\columnwidth}{@{\extracolsep{\fill}}lcccccc@{}}
\toprule
Model / Domain & $N$ & KEEP3 & KEEP1 & TAG3 & REWRITE3 & $p_{\mathrm{K3-CLR}}$ \\
\midrule
\multicolumn{7}{@{}l}{\emph{Qwen2.5-3B-Instruct ($N=101$)}}\\
Amount & 16 & 16 & 12 & 15 & 0 & $3.05\times10^{-5}$ \\
Length & 30 & 25 & 17 & 13 & 0 & $5.96\times10^{-8}$ \\
Time & 21 & 17 & 21 & 19 & 0 & $1.53\times10^{-5}$ \\
Mass & 34 & 15 & 1 & 3 & 0 & $6.10\times10^{-5}$ \\
\midrule
\multicolumn{7}{@{}l}{\emph{Llama-3.1-8B-Instruct ($N=36$)}}\\
Amount & 13 & 13 & 12 & 13 & 3 & $2.44\times10^{-4}$ \\
Length & 2 & 2 & 0 & 2 & 0 & $0.500$ \\
Time & 18 & 14 & 6 & 14 & 0 & $1.22\times10^{-4}$ \\
Mass & 3 & 1 & 0 & 1 & 0 & $1.000$ \\
\bottomrule
\end{tabular*}
\end{table}

\section{Discussion, Engineering Mitigations, and Limitations}
\subsection{Mechanisms and Cross-Model Insights}
Our paired comparison isolates the effect of retained prior-contract exchanges when the target schema, upgrade notice, and request are held fixed. Zero-error baselines under CLEAR and UNREL3 across both models confirm that neither Qwen2.5-3B-Instruct nor Llama-3.1-8B-Instruct struggles with the English target request or v2 schema in isolation. Thus, the high KEEP3 error rates reflect sticky in-context scaling interference from truthful historical calls rather than baseline conversion incompetence. Notably, scaling model capacity from 3B to 8B does not mitigate this vulnerability: Llama-3.1-8B-Instruct exhibits even higher KEEP3 carryover and completely ignores receipt expiration tags.

\subsection{Practical Engineering Mitigations}
Our experimental contrasts yield three concrete engineering safeguards for tool-calling agent systems undergoing contract evolution. First, agents should apply deterministic context normalization rather than passive expiration annotations. Because TAG3 fails across monetary and temporal directions in both models---and is entirely ineffective on Llama-3.1-8B-Instruct---runtime middleware should automatically rewrite retained pre-upgrade tool calls and receipts into current-version units (REWRITE3) or isolate prior sessions across contract boundaries (CLEAR), suppressing carryover to zero in Qwen2.5-3B-Instruct and by nine-tenths in Llama-3.1-8B-Instruct. Second, API designers should avoid silent numeric-unit upgrades under identical parameter signatures. Replacing bare numeric fields with explicit unit-qualified parameter names or structured value--unit objects converts implicit semantic drift into explicit syntactic constraints. Third, because models almost never self-correct after an accepted wrong write (Table~\ref{tab:outcomes})---and wrong writes frequently trigger false-completion replies---execution servers should enforce lightweight pre-commit scale guards alongside dimensional validation~\cite{dimlock}, flagging order-of-magnitude ($100\times$ or $1000\times$) mismatches against the user's stated quantity before persisting state.

\subsection{Scope and Limitations}
Several boundary conditions qualify generalization. Because the common eligibility gate conditions on accurate pre-target source histories, pooled rates depend on each model's eligible direction mix; in particular, Llama-3.1-8B-Instruct's higher v1 conversion attrition leaves 36 eligible tasks concentrated in monetary and temporal directions. Moreover, our evaluation uses synthetic English setter templates and deterministic greedy decoding rather than multi-hop production traces or temperature replications. While UNREL3 matches KEEP3 in prefix token length, TAG3 and REWRITE3 add explanatory text without length matching, so prompt-level contrasts cannot isolate a single causal token feature.

\section{Conclusion}
Across frozen 240-task English evaluations on Qwen2.5-3B-Instruct and Llama-3.1-8B-Instruct, retaining verified old-unit tool histories causes severe first-attempt encoding carryover relative to zero-error cleared and length-matched unrelated histories. Carryover intensifies with additional retained turns, affects fine-to-coarse upgrades most acutely, and persists or worsens under passive receipt expiration tags. Combining schema-consistent history normalization, explicit unit binding, and pre-commit scale validation offers a practical path toward reliable tool execution across contract upgrades.

\section*{Conflict of Interest}
The author(s) declare(s) that there is no conflict of interest regarding the publication of this paper.

\bibliographystyle{IEEEtran}
\bibliography{references}

@IEEEtranBSTCTL{IEEEexample:BSTcontrol,
  CTLuse_forced_etal       = "yes",
  CTLmax_names_forced_etal = "3",
  CTLnames_show_etal       = "1",
  CTLuse_url               = "no"
}

@article{qwen25,
      title={Qwen2.5 Technical Report}, 
      author={Qwen and An Yang and Baosong Yang and Beichen Zhang and Binyuan Hui and Bo Zheng and Bowen Yu and Chengyuan Li and Dayiheng Liu and Fei Huang and Haoran Wei and Huan Lin and Jian Yang and Jianhong Tu and Jianwei Zhang and Jianxin Yang and Jiaxi Yang and Jingren Zhou and Junyang Lin and Kai Dang and Keming Lu and Keqin Bao and Kexin Yang and Le Yu and Mei Li and Mingfeng Xue and Pei Zhang and Qin Zhu and Rui Men and Runji Lin and Tianhao Li and Tianyi Tang and Tingyu Xia and Xingzhang Ren and Xuancheng Ren and Yang Fan and Yang Su and Yichang Zhang and Yu Wan and Yuqiong Liu and Zeyu Cui and Zhenru Zhang and Zihan Qiu},
      year={2025},
      eprint={2412.15115},
      archivePrefix={arXiv},
      primaryClass={cs.CL},
      url={https://arxiv.org/abs/2412.15115}, 
      journal={arXiv preprint arXiv:2412.15115}
}

@article{llama3,
  title={The llama 3 herd of models},
  author={Grattafiori, Aaron and Dubey, Abhimanyu and Jauhri, Abhinav and Pandey, Abhinav and Kadian, Abhishek and Al-Dahle, Ahmad and Letman, Aiesha and Mathur, Akhil and Schelten, Alan and Vaughan, Alex and others},
  journal={arXiv preprint arXiv:2407.21783},
  year={2024}
}

@inproceedings{dimlock,
  title={Runtime Verification of Dimensional Semantics in Checkpointed Large Language Model Tool Workflows},
  author={Mazumdar, Aditya},
  booktitle={Proceedings of the Second Workshop for REsearch on Agent Language Models (REALM 2026)},
  pages={800--806},
  year={2026}
}

@article{wang2026fcsurvey,
  title={Function calling in large language models: Industrial practices, challenges, and future directions},
  author={Wang, Maolin and Zhang, Yingyi and Yu, Bowen and Hao, Bingguang and Peng, Cunyin and Chen, Yicheng and Zhou, Wei and Gu, Jinjie and Zhuang, Chenyi and Guo, Ruocheng and others},
  journal={ACM Computing Surveys},
  volume={58},
  number={9},
  pages={1--37},
  year={2026},
  publisher={ACM, New York, NY}
}

@inproceedings{toolweave2026,
  title={ToolWeave: Structured synthesis of complex multi-turn tool-calling dialogues},
  author={Khandelwal, Dinesh and Punnavajhala, Gnana Prakash and Bhargav, GP Shrivatsa and Pandey, Gaurav and Joshi, Sachindra and Karanam, Hima and Raghu, Dinesh},
  booktitle={Proceedings of the 2026 Conference on Empirical Methods in Natural Language Processing},
  pages={9827--9861},
  year={2026}
}

@article{crouse2026stateless,
  title={Simulating Complex Multi-Turn Tool Calling Interactions in Stateless Execution Environments},
  author={Crouse, Maxwell and Abdelaziz, Ibrahim and Fadnis, Kshitij and Patel, Siva Sankalp and Basu, Kinjal and Gunasekara, Chulaka and Kumaravel, Sadhana and Munawar, Asim and Kapanipathi, Pavan},
  journal={arXiv preprint arXiv:2601.19914},
  year={2026}
}

@article{modecrua2026mtrl,
  title={Multi-turn reinforcement learning for tool-calling agents with iterative reward calibration},
  author={Modecrua, Wachiravit and Kaewtawee, Krittanon and Pachtrachai, Krittin and Kraisingkorn, Touchapon},
  journal={arXiv preprint arXiv:2604.02869},
  year={2026}
}

@article{itc2026,
  title={Enhancing Tool Calling in LLMs with the International Tool Calling Dataset},
  author={Zhang, Zuoyu and Zhu, Yancheng},
  journal={arXiv preprint arXiv:2603.05515},
  year={2026}
}

@inproceedings{bfcl,
  title={The berkeley function calling leaderboard (bfcl): From tool use to agentic evaluation of large language models},
  author={Patil, Shishir G and Mao, Huanzhi and Yan, Fanjia and Ji, Charlie Cheng-Jie and Suresh, Vishnu and Stoica, Ion and Gonzalez, Joseph E},
  booktitle={Forty-second International Conference on Machine Learning},
  year={2025}
}

@inproceedings{toolsandbox,
  title={Toolsandbox: A stateful, conversational, interactive evaluation benchmark for llm tool use capabilities},
  author={Lu, Jiarui and Holleis, Thomas and Zhang, Yizhe and Aumayer, Bernhard and Nan, Feng and Bai, Haoping and Ma, Shuang and Ma, Shen and Li, Mengyu and Yin, Guoli and others},
  booktitle={Findings of the Association for Computational Linguistics: NAACL 2025},
  pages={1160--1183},
  year={2025}
}

@article{carefulbench2026,
  title={CAREFUL-Bench: Effect-Aware, Judge-Free Evaluation of Multi-Turn LLM Function Calling},
  author={Kovalenko, Alexander and Redchych, Artem},
  journal={arXiv preprint arXiv:2611.02978},
  year={2026}
}

@inproceedings{dewynter2026icl,
  title={Is In-Context Learning Learning?},
  author={De Wynter, Adrian},
  booktitle={International Conference on Learning Representations},
  volume={2026},
  pages={101317--101355},
  year={2026}
}

@inproceedings{niu2025entrainment,
  title={Llama see, llama do: A mechanistic perspective on contextual entrainment and distraction in LLMs},
  author={Niu, Jingcheng and Yuan, Xingdi and Wang, Tong and Saghir, Hamidreza and Abdi, Amir H},
  booktitle={Proceedings of the 63rd Annual Meeting of the Association for Computational Linguistics (Volume 1: Long Papers)},
  pages={16218--16239},
  year={2025}
}

@inproceedings{laban2026lost,
  title={Llms get lost in multi-turn conversation},
  author={Laban, Philippe and Hayashi, Hiroaki and Zhou, Yingbo and Neville, Jennifer},
  booktitle={International Conference on Learning Representations},
  volume={2026},
  pages={54738--54778},
  year={2026}
}

@article{liu2026intent,
  title={Intent mismatch causes llms to get lost in multi-turn conversation},
  author={Liu, Geng and Zhu, Fei and Feng, Rong and Ma, Changyi and Wang, Shiqi and Meng, Gaofeng},
  journal={arXiv preprint arXiv:2602.07338},
  year={2026}
}

@inproceedings{singh2026mtosc,
  title={Mt-osc: Path for llms that get lost in multi-turn conversation},
  author={Singh, Jyotika and Tu, Fang and Ballesteros, Miguel and Sun, Weiyi and Ghoshal, Sandip and Yuan, Michelle and Benajiba, Yassine and Ravi, Sujith and Roth, Dan},
  booktitle={Findings of the Association for Computational Linguistics: ACL 2026},
  pages={27137--27160},
  year={2026}
}

@article{xie2026history,
  title={From History to State: Constant-Context Skill Learning for LLM Agents},
  author={Xie, Haoyang and Wang, Xinyuan and Wang, Yancheng and Zhao, Puda and Ju, Feng},
  journal={arXiv preprint arXiv:2605.05413},
  year={2026}
}

@article{toolrobust,
  title={ToolRobustBench: Stage-wise perturbation evaluation and failure diagnosis for tool-calling agents},
  author={Zheng, YiShan and Wu, Yuan and Chang, Yi},
  journal={arXiv preprint arXiv:2608.23635},
  year={2026}
}

@inproceedings{structhallu,
  title={StructHallu-Drift: Benchmarking Structured Hallucinations Under Schema Evolution in LLMs},
  author={Hasan, Mujtaba},
  booktitle={Proceedings of the First Workshop on Structured Understanding, Retrieval, and Generation in the LLM Era (SURGeLLM 2026)},
  pages={333--343},
  year={2026}
}

@article{chattopadhyay2026drift,
  title={Robust Function Calling for LLM Agents Under Interface Drift},
  author={Chattopadhyay, Aniruddha and Halder, Kanishka and Roy, Partha Sarathi},
  journal={arXiv preprint arXiv:2610.23342},
  year={2026}
}
\end{document}